# Neo-Vitalist Intuitions About AI Consciousness

Hakwan Lau[1,2,3,4]

[1]Center for Neuroscience Imaging Research, Institute for Basic Science, Suwon, Republic of Korea

[2]Department of Brain Science and Engineering, Sungkyunkwan University, Suwon, Republic of Korea

[3]Department of Biomedical Engineering, Sungkyunkwan University, Suwon, Republic of Korea

[4]Department of Intelligent Precision Healthcare Convergence, Sungkyunkwan University, Suwon, Republic of Korea

Correspondence: hakwan@gmail.com

## Abstract

Some authors argue that current AI is not conscious, or may never be, because consciousness requires biological substrates. But showing that the brain's substrate matters does not by itself challenge computational functionalism. Nor does identifying common misconceptions about computation, or limitations in mainstream consciousness research, give us positive reasons to accept biological naturalism. We need an account of why and how the proposed biological properties matter specifically to subjective experience. Unless there are good reasons to rule out that these same considerations would also apply to cognition in general, one wonders why language models and robots already function relatively well despite the absence of biological substrates. Stronger versions of biological naturalism resemble historical vitalist inferences that exceeded what the experiments established. I end by considering a possible future AI whose reports of experience arise from reliable self-monitoring and competent use of the relevant concepts, rather than imitation or sycophancy. This would not prove that the AI is or will be conscious. But if no relevant testable difference remains between humans and AI in such future scenarios, insisting that only humans are conscious may no longer reflect a meaningful scientific statement, but rather, merely the expression of a personal worldview.

## 1. Biological Naturalism vs. Biology?

Biological naturalism refers to the view that conscious experiences may require biological substrates (1–4). The contrasting view, computational functionalism, holds that consciousness requires the right kind of computations; *to the extent that* these computations can be adequately supported, the relevant substrate can be anything.

But what exactly does it mean for the substrate to be biological? In modern biology, we generally seek to understand how things work mechanistically (5,6). A gene has a molecular structure, but we do not explain its role simply by saying that it is biological. We explain *how* its structure allows it to store, transmit, or regulate information. We ask similar questions about metabolism and reproduction. The substrate matters because of what its properties allow it to *do*.

So it is not always clear what it means to say that the substrate matters in a way that cannot be explained through its effects. If something functions as a brain, why should we care whether it is made of carbon or something else? Of course, all the brains we know are carbon-based. But for a biological explanation, that fact matters because it helps explain how they work. It should not be where the explanation stops.

So the question should be what a particular substrate contributes, and whether another substrate could make the same contribution. If not, we need to know why. Without answering these questions, a mere insistence on the necessity of some ‘biological properties’ may well run against the very scientific logic of modern biology. This is because evolution selects for functions. As such thinking of biological ‘substrates’ outside of this context is likely a misguided scientific endeavor (7).

## 2. What Is Special About Subjective Experience?

Of course, the foregoing does not mean that every function is a computation. Nor does it mean that simulating a biological process reproduces the process itself. So perhaps the more reasonable biological naturalist claim we should consider is that some brain processes, specifically consciousness, cannot be adequately described in computational terms alone. In other words, the brain may be more than a computer. Some properties of its substrate might therefore matter in ways that an ordinary computer does not reproduce.

To this, the reply is: sure. The brain is certainly not exactly like the digital computers we build and use every day. But the heart is not just a pump either. It also releases hormones and has its own nervous system. Still, it is useful to think of the heart primarily as a pump for circulating blood. Likewise, computational approaches have been useful for understanding language, motor control, and other brain functions. As such, the approach is not some idiosyncratic philosophical preference. It is just standard modern neuroscience.

Of course, computation may or may not turn out to be exactly the entire story for these functions. Our current computational models of language and motor control are certainly incomplete. But incompleteness does not tell us whether the missing details are indispensable to reproducing a capacity, or whether we need a totally different system to fully model the relevant functions.

The progress of AI makes this distinction hard to ignore. We have large language models that produce elegantly written sentences and robots that can do backflips. They do not do everything humans do, and reproducing a capacity does not establish that they reproduce its human mechanism. Still, some impressive capacities can evidently be achieved without having substrates that are biological.

A biological naturalist can accept this and maintain that subjective experience is different. But *why* should experience require something that these capacities do not? What exactly are the biological properties that it needs? And what evidence connects that property to experience, rather than merely to the way a human brain produces intelligent behavior?

Perhaps metabolism is important. Perhaps homeostasis is important. Perhaps an agent needs to keep itself alive. These are all interesting possibilities, indeed. But these relevant mechanisms seem clearly not to serve consciousness alone. That may be just as expected because biological mechanisms often have several roles. But we do need reasons to connect the proposed property to conscious experience, specifically. So the idea is that *somehow,* language models and robots do just fine, more or less, but for conscious experiences to arise at all, we need these properties. For biological naturalism to be a meaningful scientific hypothesis, it would be useful to spell out exactly how.

## 3. The Substrate Matters, but So What?

With this question in mind, we can look at the evidence offered for biological naturalism.

For example, Seth, Block, and Tononi (2026) write that “Evidence that the substrate of the brain matters for its function is evidence against computational functionalism.” On the most straightforward reading, this just doesn’t follow. Of course the substrate matters. If we kill all the neurons, the brain stops working. But this is not a prediction that computational functionalism has any trouble with.

Likewise, if I pour coffee into my computer, it may stop working too. That does not challenge the idea that it is a computer, or that what it does is primarily computation. Computations need a physical substrate. The claim of computational functionalism is that *some* other substrates could in principle do the same job (to the extent that the right conditions are met), not that any substrate in any state would do. So, of course the substrate matters, to the computational functionalist just as to everyone else.

Perhaps the authors mean something more specific. They point out that the distinction between hardware and software is less clear in brains than in ordinary computers. But to the extent that this is true, isn’t it true for all brain functions? What does it specifically have anything to do with conscious experiences?

Block (2025) also considers whether the detailed electrochemical properties of synapses matter to consciousness. But such details matter to computations in general too. In neural network models, changing the synaptic function, even by some minor mathematical details, can certainly change the model functions overall (8).

The appeal to anesthesia has a similar problem. Some anesthetics act on synaptic processes. But anesthesia does not generally provide a clean, selective removal of subjective experience while leaving everything else intact. It can affect responsiveness, memory, and other cognitive capacities too.

These observations may help identify how biological brains *normally* sustain consciousness – *as well as* general cognitive capacity. But that is quite far from establishing that the relevant contribution cannot be made by an artificial system. And if such very general contributions indeed necessarily required the exact biological substrates, we are back to the problem of having to explain why language models and robots function so well without them.

## 4. Different Systems, Different Standards?

Advocates of biological naturalism often stress that consciousness is not the same as intelligence. An agent can be intelligent without having subjective experiences. Of course, these are different concepts. But this distinction does not by itself count against AI consciousness.

It is also worth asking how the distinction is used when assessing animals. The New York Declaration on Animal Consciousness, signed by many biological naturalists, describes strong ‘scientific support’ for consciousness in mammals and birds, and a ‘realistic possibility’ in a wider range of animals. What justifies these claims?

Many of the studies discussed concern what animals can do: detect stimuli, remember events, learn associations, and adjust their behavior when conditions change. These are interesting findings about cognition. But their relevance to subjective experience is far more controversial. When similar capacities appear in AI, we are rightly reminded that intelligent behavior is not consciousness. What makes the animal findings more informative? If the answer is simply that they are biological, are we not then just begging the question?

Nor is being biological enough for consciousness, of course. Metabolism and homeostasis do not lead most researchers to attribute consciousness to every living thing. So, certainly, even though consciousness is not the same as intelligence, intelligent behavior is often very much a relevant consideration. The biological naturalist’s point is that somehow, the biological substrate is necessary, but not sufficient. Perhaps the idea is that we are conscious, and we are biological. So other biological entities may share some important features with us, without which conscious experiences may be unlikely.

But other biological cases like brain organoids make the issue more challenging perhaps. Recently researchers have started to discuss their processing capacities and proposed neural markers of consciousness (9). But again, these markers reflect pretty rudimentary cognitive capacities. Both current AIs and very simple organisms may already pass some of these tests. If, one day, some simple organoids on a petri dish were to pass these tests, are we really going to accept that they are conscious while a far more sophisticated AI isn’t? I return to this problem in section 6.

Other cases also make it difficult to see a consistent standard. For example, integrated information theory (IIT) attributes experience to very simple systems of inactive logic gates (10). Yet, when some researchers discuss the implications of the theory for fetuses, they say that they would not consider human fetuses in early stages of development to be conscious (11,12). More strangely, fetuses are biological and inactive logic gates are not, yet the originator of IIT now also endorses biological naturalism, and specifically invokes the theory as a reason why AIs may not be conscious (4).

All of this may seem quite confusing indeed. The concern is that the standards can seem to change from case to case. Behavior matters, until it is produced by a machine. Biology matters, until we consider a biological system that we do not want to call conscious. A theory is invoked, but the less intuitive consequences of the same theory are neglected. Together with the lack of convincing positive evidence for the view so far, it may be hard to avoid the impression that some judgments might have actually begun with nothing but an intuition, with the justifications made up afterward.

## 5. What Went Wrong With Vitalism?

The strong intuitions against AI consciousness, held by some, may remind us of vitalism. Some defenders of biological naturalism may take the comparison as an insult, as if they were being likened to charlatans. But many vitalists were serious scientists who did important experiments. The problem was not necessarily their data or their conduct.

Consider Hans Driesch. In 1891, he separated the two cells of an early sea urchin embryo. Each could develop into a smaller but complete larva (13). This challenged the idea that each cell was already assigned to produce a fixed part of the animal. But Driesch went further. He came to argue that development required a special, non-physical organizing principle. The experiment showed that one account of how embryos develop was wrong. It did not show that development could not be explained by physical mechanisms. Rejecting one explanation is not the same as ruling out a whole kind of explanation.

Fermentation offers another example (14). Pasteur’s experiments helped establish that living yeast cells produce it. But did fermentation require the cells to remain alive, or could the machinery they produced keep working without them? Nägeli failed to extract an active ferment and concluded that fermentation depended on living protoplasm itself. In 1897, Buchner showed that cell-free yeast extracts could ferment sugar after all. The mistake was to treat an unsuccessful experiment as establishing a biological limit. Failing to make the process work outside living cells did not show that it could only happen inside them.

Perhaps the common lesson here is: Not currently having an immediately satisfying mechanistic explanation is not the same as having shown that something much more radical is required; we all tend to be too quick to jump to conclusions that are fitting to our personal worldviews.

One might object that vitalism is now discredited, making the comparison unfair. But if generating testable predictions is really “all it takes” to make a theory scientific, as some defenses of IIT suggest, then vitalism - and for that matter Flat Earth theory - are all “genuinely scientific” (15). Perhaps, for this field, this has indeed become the standard nowadays. But we should probably also consider what else may be needed for meaningful scientific progress.

## 6. Confusing Experience With Other Capacities

So far, I have been critical of biological naturalism. But I should also explain why I think it has some appeal. Part of the reason may be that the alternative has not always looked convincing either.

Computational approaches are standard in neuroscience. But their usefulness does not establish computational functionalism as a theory of subjective experience. Within this broad tradition, some researchers move too easily from explaining general cognitive capacities to claiming that they have explained experience itself.

I have helped muddy these waters myself. In 2017, I co-authored “What Is Consciousness, and Could Machines Have It?” (16). I now regret much of how we framed the issue. The paper did not keep subjective experience clearly enough apart from general perceptual and cognitive capacities.

This is a common problem in the field. Researchers say they are looking for the neural basis of subjective experience. In practice, they often compare ordinary perception with severely impaired perception, or a normal waking state with coma or anesthesia (11,17). These comparisons change many things at once. They may reveal mechanisms for sensory processing, memory, access to information, or the ability to respond. They do not automatically isolate experience itself.

This is also why applying the resulting markers to organoids, as advocated by some authors, can seriously mislead us (9). An organoid may have some capacity to process information. If a marker tracks general perceptual and cognitive capacities in humans, its presence in an organoid does not settle whether the organoid has subjective experience. It just means that the organoid may have some basic general capacities for processing information.

In the 2017 paper, we called one broad kind of processing C1: making information available for flexible use. We called another C2: monitoring one's own processing. Looking back, I think this framing had two unfortunate effects. It made a general capacity for using information sound too close to subjective experience. It also made the relevant form of self-monitoring sound too much like explicit reflection. Experience may instead depend on implicit self-monitoring (18,19), not on deliberately thinking about one's own thoughts. Nor should it simply be identified with C1.

Given the popularity of these approaches, it is understandable that an AI researcher might think that implementing the proposed mechanisms would support a claim of machine consciousness (20). A model might have something like a shared workspace, for example. That would be interesting as an account of how it generally processes information, just like brains do. But it tells us little about whether the model has subjective experiences.

I can therefore understand the motivation to push back against mainstream neuroscience approaches to consciousness. If familiar approaches make it too easy to call a machine conscious, perhaps something important has been left out. But that does not establish that the missing ingredient must be biological. We can reject a premature attribution of AI consciousness without accepting a premature rejection of such possibility.

## 7. Why Would the Emperor Ever Parade Naked?

This may seem like a bleak description of the field. Some arguments against AI consciousness lack the scientific support claimed for them. Meanwhile, some familiar approaches offered in its favor have not kept their target clear. How did we get here?

In the story of the emperor's new clothes, a child points out what everyone can see, and then people realize that they are not alone in noticing it. I suspect that some colleagues outside consciousness research already see the gap between the field's public confidence and what its findings establish. But a question remains: Why would the emperor ever parade naked in the first place? Or, in the case of the current consciousness research: How could so many capable people, with serious funding and support from prominent journals, end up in this state? Without some explanation, it all seems somewhat hard to believe.

Perhaps some difficulties are unavoidable when we study consciousness. But we have also inherited a few basic confusions. The word itself has several uses: being awake, responding to the world, perceiving something, and having subjective experiences. These are related, but they are not the same. A study can begin with experience as its stated target and end up measuring the ability to perceive or respond, without the change being made clear.

Binocular rivalry is a good example to consider (11,17). Present different images to the two eyes under suitable conditions, and we often do not see a stable blend. Instead, we see one image for a while, then the other. The physical stimulation stays roughly constant while experience changes. So it seems that any brain activity that follows the alternation might reveal the neural basis of the changing experience.

But vision scientists were studying rivalry long before it became a central tool in consciousness research. What alternates is not just experience. The processing of the competing images changes too. During suppression, the image can remain on the retina while becoming harder to use for a visual task. For example, detecting a small change in that image may become more difficult (21). So a signal that follows rivalry may reflect a change in visual processing, rather than something specific to subjective experience.

Two papers published in 2016 sharpened this concern. One, by Zou, He, and Zhang, found evidence of competition between patterns whose conflicting features were invisible (22,23). Another, by Xu and colleagues, found rivalry-like activity in the visual cortex of anesthetized monkeys (24) To my mind, these findings should have changed how confidently the field used rivalry to make its larger claims. And yet, the field has more or less ignored these implications, and continues to conduct and interpret binocular rivalry experiments as if the phenomenon is specific to consciousness.

Perhaps the point is, conceptual mistakes can be among the most expensive mistakes. They are not always easy to spot to begin with, and once a field has built its methods around them, they can be extremely difficult to undo. More studies may produce more agreement about a measure without settling what the measure actually tells us. The growing literature can then look like growing support for an interpretation that was never properly established.

The involvement of prominent philosophers and public intellectuals does not necessarily solve the problem either. Some follow the empirical details closely. Others have different aims, including exploring broad possibilities and making the subject interesting to the public. Those are worthwhile activities. But their presence can give the impression that the conceptual foundations of the science are being checked more carefully than they are.

I do not think this needs to be anyone's fault in particular. Public discussion rewards striking ideas. Media attention can help attract funding and journal interest. Researchers have pragmatic reasons to work within the approaches that receive that support. Each person may be acting reasonably within their role, while the combined result gives too much weight to claims that have not earned it.

Perhaps that explains our naked parade.

## 8. Illusionist AI Consciousness

Let me not end on such a low note. Perhaps developments in AI will eventually help clarify both the question of AI consciousness and some of these problems in consciousness science. The useful starting point may be whether a model can accurately monitor its own processing, and how we could tell.

Suppose that, in the near future, we have a reliable way to test the following. We alter part of a model's internal activity without telling it, then ask what changed. Perhaps we can at some point unequivocally establish that its answer comes from information about its current internal state, rather than its documentation or other external sources. We would also need to establish the limits of this ability. Getting some answers right would not make every self-report generally reliable.

Now suppose we can also establish that the model truly grasps the concepts of subjective experience, phenomenal consciousness, etc, as well as we do. Suppose, further, that we can trace how its reports are produced. We can test whether they depend on its internal states rather than a prompt asking it to claim consciousness, and investigate the influence of training examples and familiar opinions about AI. We may never rule out every possible influence. But imagine that we can rule out ordinary imitation well enough to study its self-reports seriously.

I am not suggesting that we can already do all this (25,26), or that we will necessarily be able to soon. But suppose we can. My guess is that many current systems tested this way would not report having subjective experiences. Still, people would try different designs, perhaps including new perceptual and self-monitoring mechanisms. Eventually, a system might answer yes, with the answer reliably arising from those mechanisms rather than from a request or mere expectation to say yes.

What should we make of that? Someone may say: the system is reporting what it represents as true about itself, but it is simply mistaken. It thinks that it has subjective experience, when in fact it does not. Its consciousness is an illusion (27) .

But are we humans in a fundamentally different position? What guarantees that our own reports are not produced in a similar way? We trust them because they seem to arise from access to our own mental states. If we can explain the AI's reports in comparable terms, we need a reason to discount its reports without discounting ours as well.

At that point, perhaps many scientists would accept that the AI is not really different from us in a scientifically meaningful way, regarding whether we have subjective experiences. Would this prove that it has phenomenal consciousness? I’m not sure. But if one still insists that we have it and the AI does not, we should ask what could scientifically establish that difference. If the answer is that nothing ever could, then the debate may just become a matter of differences in personal worldviews.

## 9. Concluding Remarks

The upshot of this paper is that we need to ask whether biological naturalists are giving positive arguments for their view, or merely correcting trivial misconceptions and pointing out problems with mainstream neuroscience accounts. These may be good things to discuss. But they do not establish biological naturalism. If metabolism, homeostasis, or some synaptic property is supposed to be necessary for experience, we need to know how and why. And if the relevant evidence and considerations are so general and vague that it is difficult to see why they shouldn’t also apply broadly to other cognitive functions – as they seem to now – then the success of language models and robots, despite their lack of biological substrates, needs explaining too.

To the extent that these questions remain unanswered, biological naturalism probably should not be considered just another ordinary scientific hypothesis. To insist that a substrate matters beyond a mechanistic account of its contribution is to depart from how biological explanation usually works. Given this general problem, and the shifting standards applied to animals, fetuses, organoids, and logic gates, advocating the view too strongly in the public media and in high-profile academic journals will likely lead to more confusions.

## Acknowledgements

I thank Matthias Michel and Jorge Morales for helpful comments.